\documentclass[letterpaper, 10 pt, conference]{ieeeconf}  

\IEEEoverridecommandlockouts                              

\usepackage{graphics} 
\usepackage{epsfig} 
\usepackage{mathptmx} 
\usepackage{times} 
\usepackage{amsmath} 
\usepackage{amssymb}  
\usepackage{xcolor}
\usepackage{colortbl}
\usepackage{url}
\usepackage{gensymb}
\usepackage{algorithm}
\usepackage{algpseudocode}
\usepackage{listings}
\usepackage{caption}
\usepackage{xspace}
\usepackage{mathtools}
\usepackage{tabularx} 
\usepackage{booktabs} 
\usepackage{siunitx}  

\usepackage{hyperref}
\hypersetup{
    colorlinks=true,
    linkcolor=blue,
    filecolor=magenta,      
    urlcolor=blue
}
\def\BibTeX{{\rm B\kern-.05em{\sc i\kern-.025em b}\kern-.08em
    T\kern-.1667em\lower.7ex\hbox{E}\kern-.125emX}}
\usepackage{balance}

\newcommand{\commenting}[1]{}
\newcommand{\todo}[1]{\textbf{\color{red} TODO: #1}}

\newcommand{\skill}[0]{\textit{Skill}\xspace}
\newcommand{\skills}[0]{\textit{Skills}\xspace}

\newcommand{\valueDomain}[1]{\textit{#1}\xspace}
\newcommand{\vd}[1]{\valueDomain{#1}}

\newcommand{\prop}[1]{\underline{#1}\xspace}
\xspaceaddexceptions{\textgreater}
\newcommand{\template}[1]{\textless#1\textgreater\xspace}

\definecolor{Gray}{gray}{0.85}
\definecolor{LightCyan}{rgb}{0.88,1,1}
\definecolor{White}{rgb}{1,1,1}

\newcolumntype{g}{>{\columncolor{Gray}}c}

\colorlet{punct}{red!60!black}
\definecolor{background}{HTML}{EEEEEE}
\definecolor{delim}{RGB}{20,105,176}
\colorlet{numb}{magenta!60!black}

\lstdefinelanguage{json}{
    basicstyle=\normalsize\ttfamily,
    numberstyle=\scriptsize,
    stepnumber=1,
    numbersep=8pt,
    showstringspaces=false,
    breaklines=true,
    frame=lines,
    backgroundcolor=\color{background},
    literate=
     *{0}{{{\color{numb}0}}}{1}
      {1}{{{\color{numb}1}}}{1}
      {2}{{{\color{numb}2}}}{1}
      {3}{{{\color{numb}3}}}{1}
      {4}{{{\color{numb}4}}}{1}
      {5}{{{\color{numb}5}}}{1}
      {6}{{{\color{numb}6}}}{1}
      {7}{{{\color{numb}7}}}{1}
      {8}{{{\color{numb}8}}}{1}
      {9}{{{\color{numb}9}}}{1}
      {:}{{{\color{punct}{:}}}}{1}
      {,}{{{\color{punct}{,}}}}{1}
      {\{}{{{\color{delim}{\{}}}}{1}
      {\}}{{{\color{delim}{\}}}}}{1}
      {[}{{{\color{delim}{[}}}}{1}
      {]}{{{\color{delim}{]}}}}{1},
}

\makeatletter
\renewcommand{\section}{\@startsection{section}{1}{\z@}{1.0ex plus 1.0ex minus 0.5ex}%
	{0.5ex plus 1ex minus 0ex}{\normalfont\normalsize\centering\scshape}}%
\renewcommand{\subsection}{\@startsection{subsection}{2}{\z@}{1.0ex plus 1.0ex minus 0.5ex}%
	{0.5ex plus 1ex minus 0ex}{\normalfont\normalsize\itshape}}%
\makeatother
    
\renewcommand{\baselinestretch}{0.97}

\title{\LARGE \bf
Managing Data Consistency and Uncertainty in Knowledge Representations for Robot Household Applications
}

\author{Andrei Costinescu and Darius Burschka$^{1}$
\thanks{*This work was supported by the Lighthouse Initiative Geriatronics by StMWi Bayern (Project X, grant no. 5140951).}
\thanks{$^{1}$All authors are with the School of Computation, Information and Technology at the Technical University of Munich. 
        {\tt\small \{andrei.costinescu, burschka\}@tum.de}}%
}

\begin{document}

\maketitle
\thispagestyle{empty}
\pagestyle{empty}

\begin{abstract}
    Knowledge representations store related properties of represented concepts, such as mass, volume, and density of objects. A change in one of them implies a change in at least another. It is important to represent knowledge about the confidence and measurement of properties for real-world robotic applications, which are inherently uncertain. Also, robots may not always have sensors that can measure properties and, thus, have to infer property values from other measurements; for example, inferring the density of a liquid by measuring its mass and volume.

    The paper presents a modeling approach for managing consistency and uncertainty of property values in the semantic knowledge representation - Concept Hierarchy. We show how to propagate property value measurements and their confidence to related properties, via proposed forward and backward inference methods, and show how a task planner can use this information from the Concept Hierarchy to tell a robot to measure unknown values, to leverage different measurements that have different sensor accuracies, and how to reduce the need to measure properties by inferring their value and confidence from related properties. 
    
    This knowledge gives the task planner the ability to coordinate sensing, planning, and acting. The proposed experiments show how to handle real-world uncertain situations, such as not knowing how much content there is inside an opaque container and whether the container is open and ready for pouring.
    
    

    
\end{abstract}

\section{INTRODUCTION}\label{sec:introduction}
Grounding collected data and abstracting it into a formal knowledge representation framework, such as knowledge bases or ontologies, is the basis for reasoning systems that can cross the boundary of simply memorizing data to inferring new data from existing one, to generalize and abstract data into more efficient representations, and to determine inconsistencies within the data. This crossing or boundary is equivalent to going from expert systems or Q\&A systems or RAG systems to intelligent systems that can reason about, not just retrieve, the data and act in the world based on it.

Both efficiently storing the data (memorizing) and analyzing it (reasoning about it) are very important processes for autonomous systems. This paper focuses on the reasoning aspect of knowledge representation methods, in particular on managing uncertain data, keeping data consistent across equivalent representations, and embedding knowledge representation systems into real-world autonomous systems.

Knowledge representation systems, like the Concept Hierarchy (CH) \cite{conceptHierarchy}, are powerful tools for describing the world and modeling relations between instances. However, without the integration of methods to verify and acquire the data to instantiate the stored knowledge, such systems lack real-world applicability and can only be used in simulated environments, where all data is known and precise.

Our world is inherently uncertain: measurements with absolute precision are impossible; we humans use different sensors for measuring the same value depending on the required precision. Sometimes, weighing in-hand is enough to get a measurement that is precise enough for the intended task; other times, a weighing scale is necessary for the needed precision of another task.
Methods to plan under uncertainty and decide on the precision of measurements are vital for autonomous systems that operate in the real world.

\begin{figure}
    \centering
    \includegraphics[width=\linewidth]{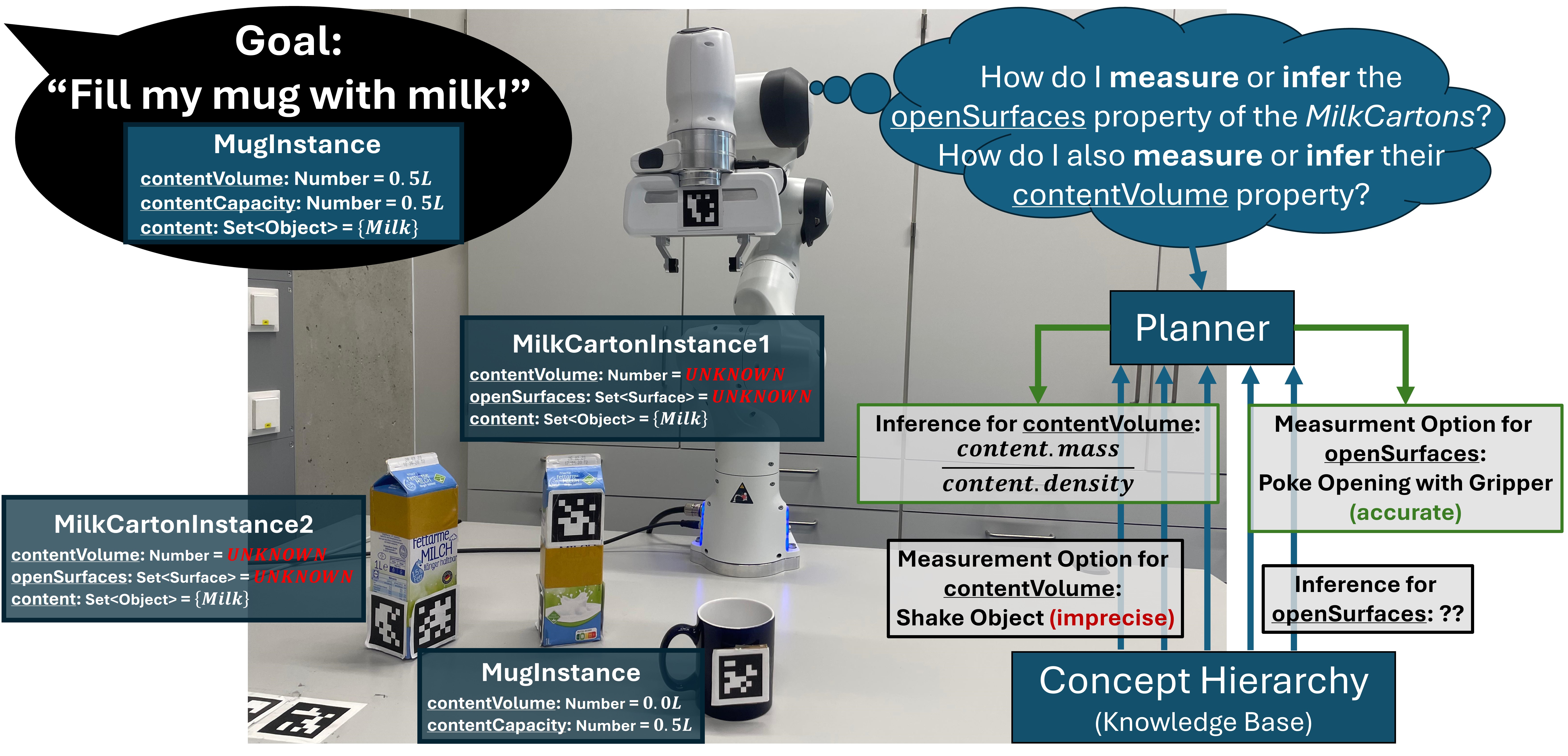}
    \caption{Autonomous robots must plan with uncertainty in real-world applications, should be aware of their own sensing abilities, and must be smart about whether to measure or infer a property value.}
    \label{fig:teaser}
\end{figure}
Moreover, as Figure \ref{fig:teaser} shows, there are sometimes multiple ways of determining unknown values or values with low confidence: using measurements of different precisions or inferring the value from already measured ones. Fusing the measurement uncertainty in data inference is important in deciding whether the inference precision is enough for the task that a robot must accomplish, or whether a new measurement of the value must occur. Measuring every property value is impossible, and, thus, a planner must efficiently leverage property measurements and property inference methods.

Furthermore, measured values may decay over time. Measuring the temperature of food taken out from the freezer is not a good indicator of the food's temperature in an hour. This decay in measurement precision over time is property-dependent and must be represented in KR systems and also taken into account in decision-making systems.

Finally, keeping knowledge consistent across different, but related representations is equally important for autonomous systems. Knowledge representation methods can specify constraints on related representations, and a reasoner must enforce that changes in one representation propagate to all related ones. Otherwise, if a container instance was measured as \prop{full} = \texttt{true}, a planner retrieving the instance's \prop{empty} property could find it to be = \texttt{true}. Inconsistent representations hinder intelligent decision-making.

Our contribution is to integrate the Concept Hierarchy (CH) into a real-world system that can measure data and act based on the measured data, not based on pre-programmed, existing, and assumed never-changing knowledge. We do that by defining robot \vd{Skills} to measure concept property values and let robots be sensors for the system. We handle the measurement uncertainty by representing the measurement variance and fusing the values of different measurements when inferring values based on measurements. 
We also extend the existing data consistency method in the CH by proposing a backward inference method to keep data consistent between different representations of the same facts. And finally, we show a method to reduce the CH knowledge to just the relevant data for a particular task goal.

\section{RELATED WORK}\label{sec:related_work}
Formal knowledge models are human-understandable systems for describing and maintaining knowledge about the world \cite{Wertheim2025ModelBasedAP}. They are not black boxes, and thus verifiable and adaptable, which is why we prefer them for safety-critical applications like human-robot collaboration. Formal models include frames, semantic networks, production rules, and logic \cite{handbook_of_kr}. 
Knowledge Graphs can represent both relations between concepts and intrinsic properties of the concepts when combined with semantics, e.g., offered by an ontology. Ontologies, used in the semantic web, have successfully been used for robotic tasks, such as preparing meals or assembling furniture. The SOMA ontology used in KnowRob \cite{knowrob, knowrob2} for the aforementioned tasks is an example of an OWL ontology based on description logics. 
We chose the Concept Hierarchy (CH) \cite{conceptHierarchy} as the formal knowledge model \cite{Wertheim2025ModelBasedAP} of the world, i.e., as our knowledge base and reasoning module, because the Prolog reasoner used by KnowRob is by default monotonic compared to the CH, which is non-monotonic. Also, the CH knowledge is written in a more user-friendly JSON format compared to OWL's XML standard.

Knowledge reasoners are used to extract new information from existing data and determine inconsistent knowledge. Most reasoners convert all knowledge into triples of (subject, relation, predicate), based on the rules of the relation, determine contradictions between triples, or create new triples of information \cite{knowrob, DescriptionLogicsHandbook}. Reasoners use various techniques for knowledge inference; forward and backward chaining are examples thereof \cite{ai_book_1}. Prolog, the reasoner used in the KnowRob system, used a goal-oriented backward chaining reasoning technique for inferring facts. \cite{conceptHierarchy} describes the property hooks as a method for forward chaining in the CH. In this paper, we extend the CH with a backward chaining knowledge inference method called computation hints.

Uncertain and unknown data must be handled by robots when acting in the world. The closed-world assumption is incompatible with uncertain and unknown data \cite{ai_book_1}. Thus, an open-world framework, like the CH, is necessary for real-world applications. In such frameworks, uncertainty in knowledge can stem from (Section 5.1 of \cite{causes_of_uncertainty}) multiple sources having different measurements, incomplete or vague data, imprecise measurements, or outdated knowledge. Methods to handle data uncertainty include probabilistic logic \cite{probabilisticLogic, probabilisticLogic2}, Fuzzy logic \cite{fuzzyLogic}, Fuzzy production rules \cite{fuzzyProductionRules}, Bayesian networks \cite{bayesianNetworks}, and Markov Chains \cite{markovChains}. Ontologies were extended, e.g. in \cite{PR-OWL}, to model uncertainty.

We base property confidence values on measurements. The measurement confidence includes the sensor's trustworthiness and the variance (accuracy) of the measurement. Furthermore, in contrast to approaches in classic ontologies \cite{ontologyWithConfidenceAsSeparateProperty}, where uncertainty is modeled as separate properties for each property, we keep track of property confidence values in the reasoner of the CH, not in the description of the knowledge. This ensures that every property will have a confidence value and is secure against updating the knowledge with new properties and forgetting to model an additional confidence property for the newly added one. Furthermore, we propagate confidence to inferred values based on the performed computation and the confidence of other arguments involved in the computation. Finally, to account for outdated knowledge, we add a property-specific time-decay factor that decreases the confidence in a property's value over time.

The Planning Domain Definition Language (PDDL) \cite{pddl} is commonly used to define model-based planning problems. A PDDL problem has domain data, i.e. the planning-problem-relevant knowledge, and a problem instance, i.e. the initial and goal configurations of the environment, as input. Many efficient solvers, such as \cite{fast-downward}, have been proposed to solve PDDL problems. PDDL extensions, such as RDDL \cite{rddl} and NPDDL \cite{npddl}, also handle unknown values by embedding sensing values and uncertain values by modelling probabilistic effects.
The CH-planner \cite{taskPlanningWithConceptHierarchy} processes goals and states specified in CH format. We extend this planner to handle unknown and uncertain values during planning.

PDDL planners work on an abstract level, not embedding agents measuring values into the planning process. However, for handling knowledge gaps and uncertainty in real-world data, embedding robotic agents both into planning as well as into execution is necessary. \cite{Wertheim2025ModelBasedAP} evaluates six model-based AI planning and execution systems for robotics that integrate robots, data consistency, and uncertainty into their framework: ROSPlan \cite{rosplan}, Clips Executive \cite{clipsx}, PlanSys2 \cite{plansys2}, SkiROS2 \cite{skiros2}, Skill-Based Architecture \cite{skill-based-architecture}, and Autonomous Robot Operating System \cite{aros}.
We present our developed MPER system that integrates a knowledge model, i.e. the CH, a planner, an extension of \cite{taskPlanningWithConceptHierarchy}, that coordinates sensing and acting, and the robot usage both during planning, e.g. to measure unknown values, and during execution.



\section{APPROACH}\label{sec:approach}
This section presents the general framework of a planning problem and illustrates how a planner must handle unknown or uncertain values, why and how data must be kept consistent across different representations, how to select the right amount of detail for the planning problem from a knowledge base, and how the Concept Hierarchy (CH), as a knowledge representation, supports this.

We use examples to concretize the presented ideas, but the applicability of our method is not limited to these examples. They simplify understanding the ideas, and it is left to the reader to imagine other application areas of our method.

\subsection{Planning}\label{ssec:planning}
The planning procedure is an extension of \cite{taskPlanningWithConceptHierarchy}. It can be summarized as follows: compute the differences between the current and the target environment, and determine and parameterize \vd{Skills} to apply the needed changes. The CH helps with determining differences between values. Thus, planning is reframed as finding \skills that solve the differences between the instance property values in the current state and in the goal state.

The planner relies on the ability to compute differences between the current and the goal states, which itself relies on a known and relatively precise current state. However, it is not always realistic that the state is (precisely) known before planning starts. Section \ref{ssec:uncertainty} presents how the CH supports the measurement of unknown values, the representation the measurement uncertainty and decay, and the fusion of the uncertainty into computations that use measured values. 
When a property is needed in a state $s$, whose value is unknown and can not be computed using computation hints to the required confidence, the planner adds $s$ to the planning horizon, a list of states at which measurements are needed.
Only if the planner cannot determine a solution without additional measurements are the states in the planning horizon analyzed, and the measurements performed.

For known and sufficiently confident property values, determining \vd{Skills} to solve a property difference is a search procedure involving 1) selecting and parametrizing the \skills that directly or indirectly modify the property, 2) solving additional unsatisfied preconditions or requirements of \skills, and 3) optimizing the \skill selection based on execution criteria, such as minimizing execution effort.

\subsubsection{Selecting and Parametrizing \vd{Skills}}
In the CH, \skills define \vd{Functions} to check and modify their properties \cite{conceptHierarchy}. We determine the \skills that \emph{directly} modify a property value by analyzing their \prop{effects} \vd{Function}.

In an example task to make a bottle $b$ contain water $w$, i.e. where the goal is specified as $w \in b\text{.\prop{content}}$, it is the bottle's \prop{content} property that must be modified. A \vd{Pour} \vd{Skill} instance $p$ defines its \prop{effects} as a) proportionally reducing the volume of each content of the \prop{from} object, then b) cloning every \prop{content} in $p.\prop{from}$ and c) inserting a proportional amount of the content from the \prop{from} instance into the \prop{into} instance.
It is obvious that the effects of \vd{Pour} modify the \prop{content} property; thus, the \vd{Pour} \skill is a candidate \skill to parametrize for solving a difference in the \prop{content} property.

What if the task were specified in a slightly different but still equivalent manner? What if the goal would not be $w \in b\text{.\prop{content}}$, but $w\text{.\prop{containedIn}} = b$? The \prop{effects} of \vd{Pour} do not modify \prop{containedIn} and, thus, the \vd{Pour} \skill would not be considered as a \skill solution for this task.

It would be a difficult job to represent all the possible effects that the \vd{Pour} \skill has on its instances, and it would make it an incredibly large list of effects. We can avoid that by knowing that the \prop{containedIn} and \prop{content} properties are \textbf{related}. Thus, we leverage the knowledge from the CH and its methods to enforce data consistency between related representations, see \ref{ssec:consistency}, to add the \vd{Pour} \skill to the search.

\subsubsection{Solving \vd{Skill} preconditions}
\skills represent preconditions in the CH in the \prop{requirements} \vd{Function}. These must be satisfied to execute the \skill and continue solving the remaining property differences. If the preconditions are not satisfied, then a sub-task is created to solve the unsatisfied preconditions. These are similar property value differences that will be solved similarly to the upper-level differences.

For example, when pouring from bottle $a$ into bottle $b$, $a \neq b$, one of the pouring \prop{requirements} is that both instances are open. Thus, the recursive task is to open both instances, which creates a new search problem with a different set of property differences to solve.


\subsubsection{Optimizing Search Based On Execution}
An optimization criterion for the search procedure is the execution effort, which we approximate by how many abilities (and possibly other \skills) are necessary to execute a \skill. From the CH, we parse the \vd{Skill}'s Behavior Tree (BT) \cite{bt_intro} and count, based on the current environment state, how many \skills will be used. This is not a fixed number because a \vd{Skill}'s BT changes depending on the \vd{Skill}'s parameters. Thus, the estimated effort depends on the \skill's parametrization.

For example, pouring water from a heavy, $2L$ bottle definitely requires more effort than pouring from a lighter, $0.5L$ bottle. Also, when pouring water with one hand into a plastic cup (that can easily roll over due to the weight of the water), additional \vd{Abilities} must be executed in the BT to ensure that the plastic cup is stable. Thus, the planner fuses both high-level, e.g. \skill selection and parametrization, and low-level information, e.g. \skill execution, to compute an optimal sequence of \skills to be passed to the agent instance(s) for execution.

At any point during planning, there can be multiple \skill instances (possibly of the same type but with different parameters) that can solve a property difference. Thus, the planner must maintain many "what-if" states of the environment resulting from executing different \skills. Keeping in memory a very detailed representation of all instance properties in every environment across the different planning states is not feasible; it is simply too much information to keep track of. It is also not necessary to represent the \prop{numberOfMolecules} or the exact \prop{shape} of a \vd{Liquid} for household pouring tasks. Thus, a method to only focus on the task-relevant knowledge is needed to make planning feasible. Our proposal to extract and use only the relevant data is presented in section \ref{ssec:reduce_ch}.

\subsection{Modeling Uncertainty and Unknown Values}\label{ssec:uncertainty}
Without the ability to sense, perceive and measure values from the environment, knowledge bases can not be embedded into safety-critical real-world systems. We define, in the CH, \skills to measure properties.
These measurements have different precisions due to different sensors: weighing objects is more precise on a scale than weighing in hand. Also, depending on the state of the object to be measured, different measuring modalities are more precise: the measurement of the velocity of a slow-moving object is more precise when using a camera than an IMU as a sensor, but it is the other way around for fast-moving objects.
We create different \skills in the CH representing different measuring methods for properties, e.g. \prop{mass}, \prop{location}, etc., and also let the \skill return the sensor precision for the measured value.
The sensor precision $\sigma_p$ of property $p$ is its measurement variance. Like probabilities, we want a precise value to have confidence of $1$ and an unknown value to have $0$ confidence. Thus, we define the measurement confidence as $e^{-\sigma_p}$.

Even with a low variance (high sensor precision), values don't remain fixed once measured. Due to other interactions, values change in the environment; some values change faster than others. For example, the \prop{temperature} of a frying pan changes much more often than its \prop{mass}. Also, during the day, the \prop{temperature} of a coffee mug changes much more than the \prop{temperature} of objects in a refrigerator.

Inspired by the half-life of radioactive elements, we define in the CH an instance-property-specific half-confidence decay time interval $\Delta t_p$. This is the time in which the system expects the confidence of a property's value be reduced to half of the measurement confidence.

 Thus, we multiply the measurement confidence with the measurement decay time to get the confidence equation \ref{eq:confidence_with_measurement_and_decay}, in which $p$ and $t$ are respectively the property and the time at which the confidence is to be computed, $\sigma_p$ is the property's measurement variance, $t_{m_p}$ is the time of the last measurement, and $\Delta t_p$ is the property's half-confidence time.
\begin{align}
    c(p, t) &= e^{-\sigma_p} \cdot 2^{-\frac{t-t_{m_p}}{\Delta t_p}} = e^{-\left(\sigma_p + ln(2)\frac{t - t_{m_p}}{\Delta t_p}\right)}\label{eq:confidence_with_measurement_and_decay}
\end{align}

Thus, with a sensor of absolute precision and at the measurement moment, the measured value's confidence $=1$ and over time this decays to $0$. Unknown values in the CH also have confidence $=0$.


\textbf{Measuring} properties is not the only way of determining their value. We can use rules to, for example, \textbf{compute} the \prop{mass} of a \vd{Liquid} by multiplying its \prop{volume} with its \prop{density}. This way of computing values is explained in \ref{ssec:consistency} and raises the question of propagating confidence values across computations: how confident is the system of the \prop{mass}, based on $c(\text{\prop{volume}}, t)$ and $c(\text{\prop{density}}, t)$?

Changes on \vd{ValueDomains} are performed by \vd{Functions} in the CH \cite{conceptHierarchy}. Thus, the result of a computation is the result of a \vd{Function}. We propose that the confidence of a \vd{Function}'s result is the product of the confidence of the \vd{Function}'s input arguments. Thus, if $m = V\rho$, then $c(\text{\prop{mass}}, t) = c(\text{\prop{volume}}, t)\cdot c(\text{\prop{density}}, t)$. In this way, using an unknown value during computation translates to the result's confidence also $=0$.

\subsection{Enforcing Consistency}\label{ssec:consistency}
There can be multiple ways of representing the same \texttt{semantic fact} in the CH. For example, \texttt{the bottle contains water} is equivalent to \texttt{water is contained in the bottle}, but is represented as different relational properties for the two concepts \vd{LiquidContainer} and \vd{Liquid}. The first fact, in which $b$ is the \vd{Bottle} ($\subset$ \vd{LiquidContainer}) instance and $w$ the \vd{Water} ($\subset$ \vd{Liquid}) instance, is represented as $w \in b\text{.\prop{content}}$. The second fact is represented as $w\text{.\prop{containedIn}} = b$. These are two properties, \prop{content} and \prop{containedIn}, that are equivalent and must be consistent during the runtime of applications.

To keep equivalent representations up-to-date during a program's runtime, 
we define \textbf{property hooks} and \textbf{computation hints} in our CH. These are rules that represent the dependence between related properties/facts/representations.

Property hooks are used in the CH when facts depend only on one other. For example, $w\text{.\prop{containedIn}} = b$ depends only on $w \in b\text{.\prop{content}}$. Thus, a change in $w \in b\text{.\prop{content}}$ directly implies a change in $w\text{.\prop{containedIn}} = b$. The syntax for defining hooks was presented in Section 3.1.5 of \cite{conceptHierarchy}. We thus define a hook on the \vd{AddToContainer\template{Instance\template{Object}}}$\left(what: w, container: b\text{.\prop{content}}\right)$ \vd{Function's} $container$ argument that sets $what\text{.\prop{containedIn}}$ to the instance, to which the \prop{content} property belongs (in this case, $b$).

We propose computation hints for facts that depend on multiple other facts, such as $w\text{.\prop{mass}} = w\text{.\prop{density}} \cdot w\text{.\prop{volume}}$. Also, we allow conditional computation rules such as: $w\text{.\prop{mass}} = w\text{.\prop{containedIn}.\prop{mass}} - w\text{.\prop{containedIn}.\prop{emptyMass}}$ if $w\text{.\prop{containedIn}} \neq \emptyset \wedge SizeOf(w\text{.\prop{containedIn}.\prop{content}}) == 1$. This rule says that the \prop{mass} of the contained instance $w$ is the difference between the \prop{mass} and the \prop{emptyMass} of the instance containing $w$, $w\text{.\prop{containedIn}}$, if $w$ is the only content inside $w\text{.\prop{containedIn}}$.

Because they depend on multiple facts, computation hints are not evaluated automatically like property hooks, but lazily: only on demand. The "demand" for computation hints appears during planning when \skills require a higher confidence from property values than they have. In such cases, the planner either creates measuring \skills to increase the confidence of values to the required amount, or runs computation hints to infer the value and thus increase the confidence of the result. The confidence of inferred values is computed as described in \ref{ssec:uncertainty}.

The confidence of the values that are used in a property's computation hint is retrieved by the planner and used to recursively trigger further computation hints or measuring skills for the values that are part of the computation. This happens in the case that the confidence of the computed result is also not high enough for the \skill requirements. For example, if $c(\text{\prop{volume}}, t) == 0$, then the computation hint for \prop{volume}, defined as $\text{\prop{volume}} = \frac{\text{\prop{mass}}}{\text{\prop{density}}}$, updates $c(\text{\prop{volume}}, t)$ to $c(\text{\prop{mass}}, t) \cdot c(\text{\prop{density}}, t)$. However, if the \prop{mass} is also unknown, then, recursively, the planner creates \prop{mass}-measuring \skills or triggers a computation hint for \prop{mass}.

\subsection{Extracting Task Relevant Knowledge}\label{ssec:reduce_ch}
It is unrealistic for a planning system to have the most reduced and compact domain data for every problem that a robot might encounter in the world, and it is unsafe to rely on a black-box, probabilistic model, such as a Large-Language-Model (LLM), to generate the reduced domain data automatically.
This part presents an approach to extract the task-relevant domain data from a large knowledge representation, e.g., the semantic web or the Concept Hierarchy (CH), for grounding the planning problem in the knowledge representation.

As per the example in \ref{ssec:ch}, in household uses, a \vd{Liquid}'s \prop{atomic structure} is not relevant when the task goal is to prepare breakfast; this is abstracted into higher level properties such as \prop{mass}, \prop{volume}, \prop{density}, \prop{viscosity}, etc. However, for chemical applications, a \vd{Liquid}'s \prop{atomic structure} is relevant for the task of combining substances.

Thus, it is the task goal that defines the level of abstraction and detail needed from the CH.
\begin{figure}
    \centering
    \includegraphics[width=\linewidth]{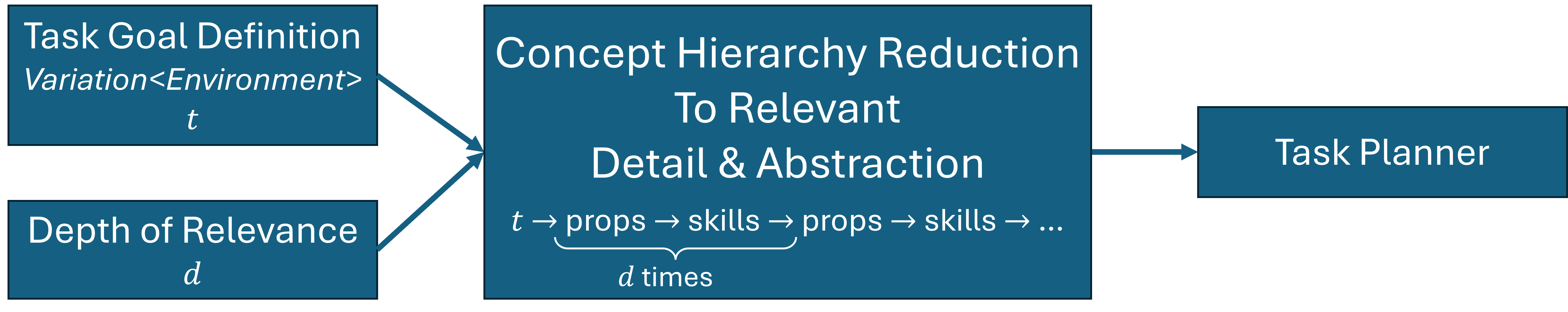}
    \caption{The task goal $t$ is used to reduce the CH to the task-relevant properties and skills. The parameter $d$ limits the context depth. This reduced CH is the planning context passed to the task planner.}
    \label{fig:reduction_to_relevant_CH}
\end{figure}

We introduce a tool, whose interface is shown in Figure~\ref{fig:reduction_to_relevant_CH}, that analyzes the 
task definition, specifically the constrained instance properties, 
and then loads only properties from other concepts that are related to the constrained properties via property hooks or computation hints. It also loads only the \vd{Skills} and \vd{Actions} which modify the current set of properties. Usually, \vd{Skills} require and use data from other properties in their \prop{requirements}, \prop{execution}, and \prop{effects}, which must also be included in the set of properties to consider. This, in turn, also expands the set of \vd{Skills} and \vd{Actions} to consider.

Thus, the tool's parameters are the task goal, specified as a \vd{Variation\template{Environment}} in CH format (see \ref{ssec:ch}), and the depth of relevance $d$, which only applies $d$ rounds of 1) extracting properties and 2) extracting the \vd{Actions} and \vd{Skills} that modify the extracted properties so far.

\subsection{Representation with Concept Hierarchy}\label{ssec:ch}
This subsection summarizes how knowledge is represented in the Concept Hierarchy (CH) \cite{conceptHierarchy}. The CH is an application-independent, semantic knowledge representation that can be used to represent the universal corpus of knowledge, i.e. all knowledge generated/extracted/inferred by humanity.

In the CH, \texttt{things} are represented as \vd{Concepts} and concept properties are used to attach semantic description to the concepts. There are two types of properties: intrinsic and relational. Intrinsic properties describe the \texttt{thing} itself, e.g. the \prop{mass} of a \vd{PhysicalEntity}, and relational properties describe relations between multiple instances, e.g. a \vd{LiquidContainer} \prop{contains} instances of \vd{Liquids}.

The range of values of properties, i.e., the property type, is called \vd{ValueDomain} and it is also a concept in the CH. In the example above, the \vd{ValueDomains} of \prop{mass} and \prop{contains} are \vd{Number} and \vd{Set\template{Instance\template{Liquid}}} respectively. We modeled the content of \vd{LiquidContainers} as a set because the insertion order was not relevant for our application.

It is important to note that not all applications need to know all the data that is stored in the universal corpus of knowledge represented in the Concept Hierarchy. For example, in household activities, 
the \prop{atomic structure} of \vd{LiquidContainer} \vd{Instances} is not important. We can abstract the \prop{atomic structure} into a not-as-detailed property \prop{shape}, which approximates object contours with primitive geometric shapes, such as cylinders, boxes, and spheres.

Thus, the task-appropriate amount of detail (abstraction) in the representation must be extracted and used for planning, learning, verification, or data management, see \ref{ssec:reduce_ch}.

To modify the value of \vd{ValueDomains}, the CH defines \vd{Functions}, which are themselves \vd{ValueDomains}, thus supporting function composition. To modify concept properties, the CH distinguishes between \vd{Actions} and \vd{Skills}. \vd{Actions} represent the abstract change in value of a concept property to a new value and \vd{Skills} represent the implementation, a method of performing that change in the real-world. For example, to change the value of a \vd{Number} \vd{ValueDomain}, the \vd{Assign\template{Number}}-\vd{Function} can be used; changing the \prop{mass} property is represented by the \vd{ChangeMass} \vd{Action}, which, for \vd{LiquidContainers}, can be implemented by the \vd{Pour} \vd{Skill}. As part of their \prop{effects}, \vd{Actions} and \vd{Skills} use \vd{Functions} to describe how the concept property values will be changed.


For specifying task goals, the CH uses a set-representation of \vd{ValueDomain} values called \vd{Variations}. They can be \texttt{empty}, \texttt{fixed}, \texttt{any}, or be a custom, \vd{ValueDomain}-specific \texttt{range} of values. For example, a range \vd{Variation\template{Number}} is the \vd{NumericIntervalVariation\template{Number}~(min: Number, max: Number)} \vd{ValueDomain}, containing all \vd{Numbers} $n$ that satisfy $min <= n <= max$. All \vd{Variations} have defined a method of sampling a value from the set and of checking whether a value is in the set. The latter method can also determine the differences to solve for the value to be contained in the target set; this is used during task planning \ref{ssec:planning}.

\subsection{\vd{Skill} Behavior Trees and Robot Execution}\label{ssec:execution}
The CH definition of \vd{Skills} contains, in its \prop{execution} \vd{Function}, the Behavior Tree (BT) composition of \vd{Agent}-specific \vd{Abilities} that are used to execute the change represented by the \skill in the environment. The BT is dependent on the environment context, the obstacles in the environment, and on the \skill's property values. \vd{Abilities} are the \textit{atomic units} of change that an \vd{Agent} can perform in the environment, such as \vd{MoveTheEndEffectorToGoalInCartesianSpace} or \vd{MoveTheEndEffectorToGoalInJoinSpace}

The \vd{Agent} concept defines an \prop{executor} property of \vd{ValueDomain} \vd{Executor}. The \vd{Executor} represents the interface between the Concept Hierarchy and a hardware controller, e.g., the real robot controller or the simulation robot controller. In its \prop{abilities} property, the \vd{Agent} stores the \vd{Abilities} that can be executed on the \vd{Executor} hardware.

The parametrization of the \vd{Ability}-instances happens in the \vd{Skills'} BT definition. For example, the target grasp point for the \vd{MoveRobotTo} \vd{Ability} depends on an object's \prop{centerOfMass} property (a stable grasp point is aligned with the object's center of mass). Thus, the \vd{Executor} just executes the \vd{Abilities} that are parametrized and sequenced by the \vd{Skill}.

The subtypes of the \vd{Executor} \vd{ValueDomain} do not necessarily have to interface with a \textbf{robot} controller; they can generally interface with other programs or applications. For example, for accessing encyclopedic knowledge, such as the \prop{density} of water or milk, we create an interface to a Large Language Model (LLM) to ask questions and process their response. For this, we create an \vd{Oracle} concept, an \vd{AnswerQuestion} \vd{Ability} for the \vd{Oracle}, and a subtype of \vd{Executor} called \vd{LLMInterface}, which is the default value of the \prop{executor} of all \vd{Oracle} instances.

\section{EXPERIMENTS}
\begin{figure}
    \centering
    \includegraphics[width=\linewidth]{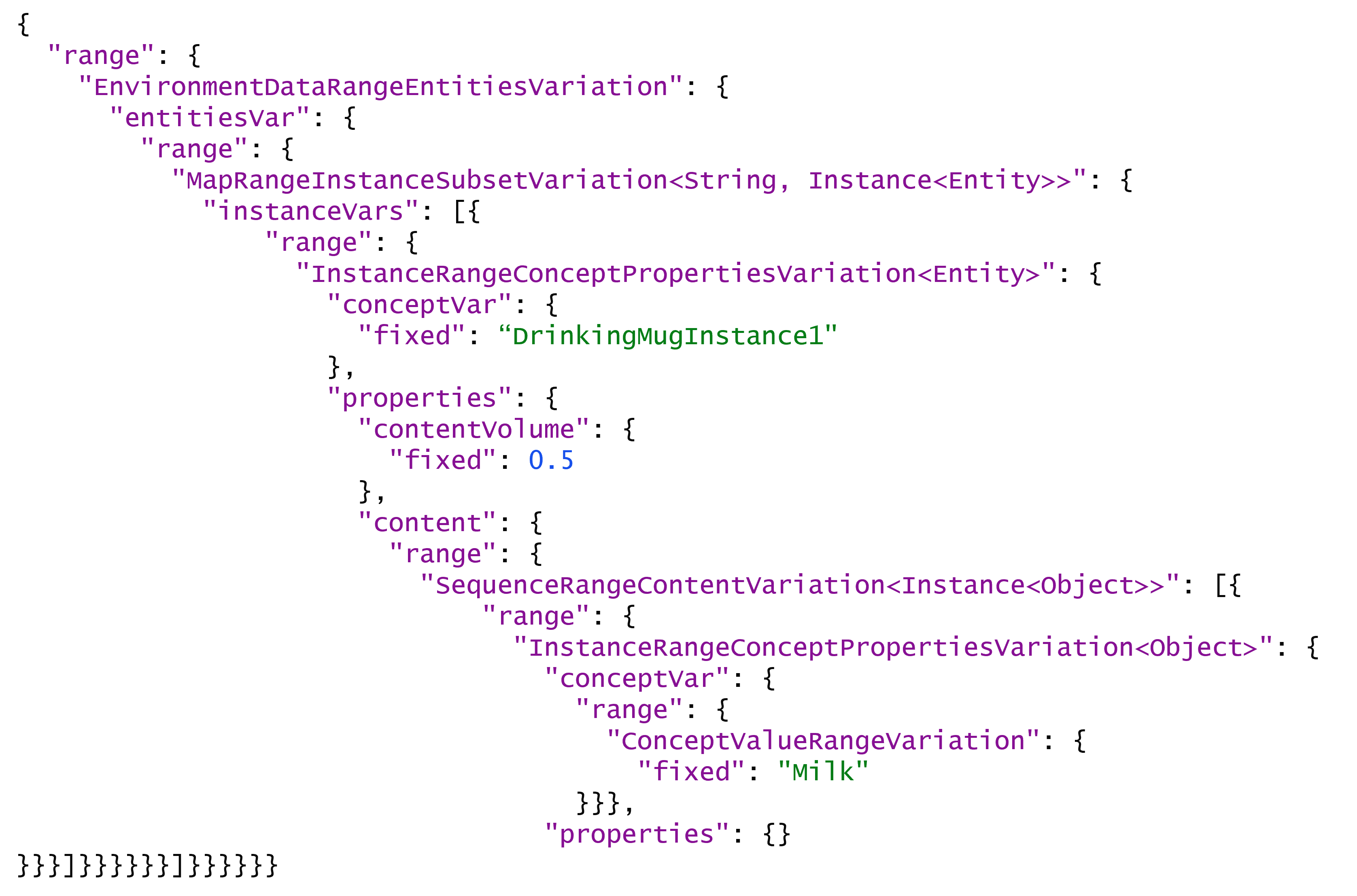}
    \caption{The task defines that the \vd{Environment} must contain the \vd{DrinkingMugInstance1} with the \prop{contentVolume} (of \vd{ValueDomain} \vd{Number}) being equal to $0.5$ and its \prop{content} (of \vd{ValueDomain} \vd{Sequence\template{Instance\template{Object}}}) being \vd{Milk} or subconcepts of \vd{Milk}.}
    \label{fig:task_goal_definition}
\end{figure}

The setup for the experiments is the task of filling a mug with $0.5L$ of milk, in the context of preparing a breakfast or dinner drink. The task is specified as the \vd{Variation\template{Environment}} of Figure \ref{fig:task_goal_definition}. The experiments show how the system handles increasingly difficult knowledge gaps.

\subsection{Common State Across all Scenarios}\label{ssec:experiment_setup}
\begin{figure}
    \centering
    \includegraphics[width=\linewidth]{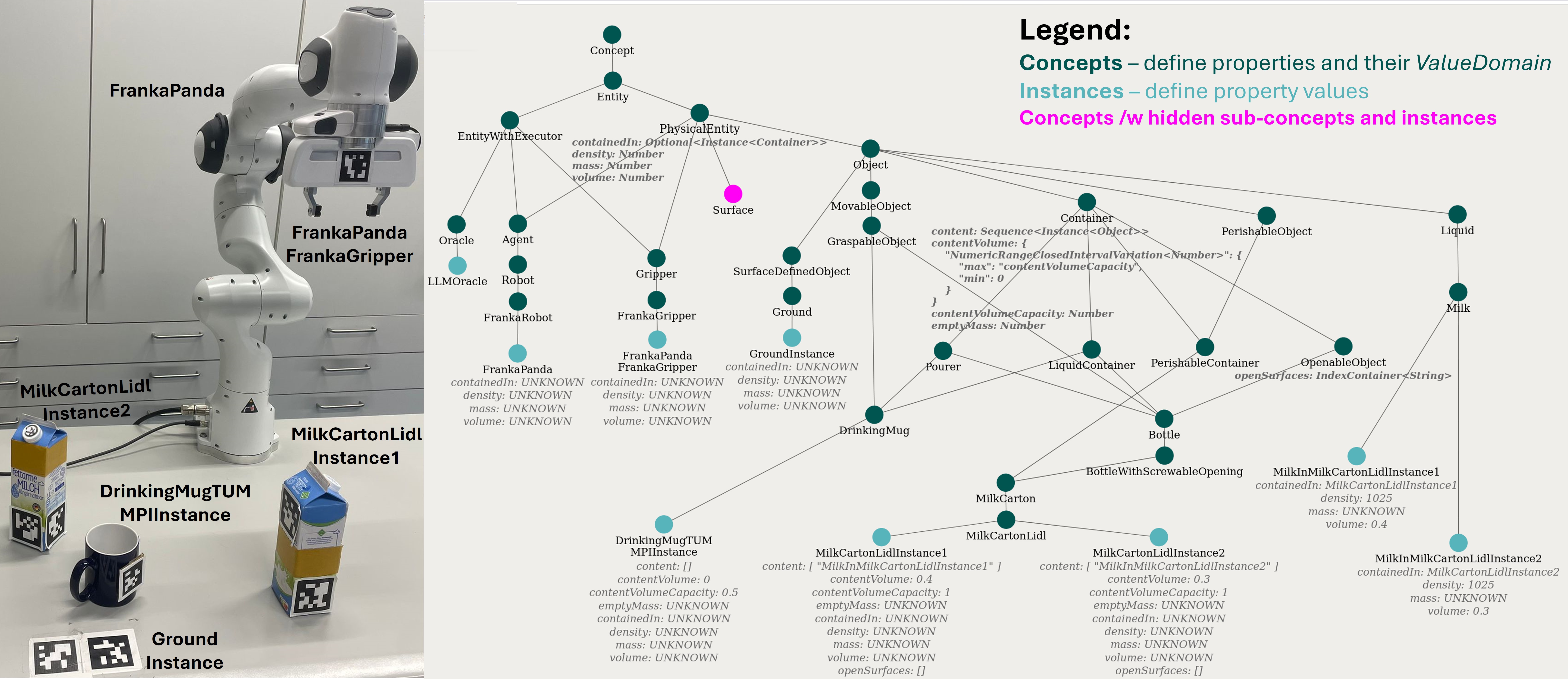}
    \caption{Left: experiment environment. Right: Representation of the environment in the CH; only the relevant \prop{properties} are shown. 
    Figure best viewed electronically.}
    \label{fig:initial_state}
\end{figure}
\begin{figure*}[ht]
    \centering
    \includegraphics[width=\linewidth]{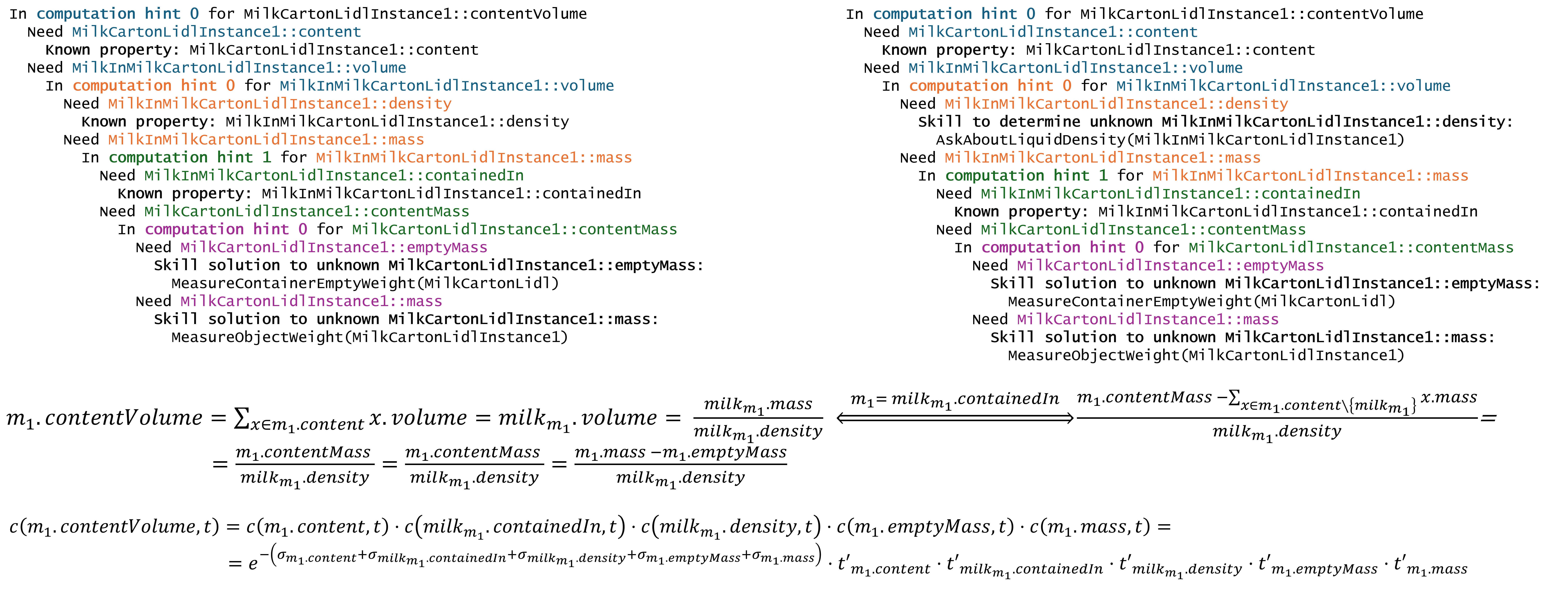}
    \vspace{-0.7cm}
    \caption{The computation hints from \ref{ssec:experiment_setup} determine $m_1$.\prop{contentVolume}. The top figures show the planner's backward inference procedure (left: density known; right: density unknown). The computation hint is written as an equation and its confidence propagation, where $t'_p$ denotes the confidence time-decay factor, is shown at the bottom.}
    \label{fig:computation_hints}
\end{figure*}
The initial environment state is shown in Figure \ref{fig:initial_state}. We model \vd{PhysicalEntities} as having \prop{mass}, \prop{volume} and \prop{density}. Also, they can be \prop{containedIn} a \vd{Container} instance, which has the \prop{content}, \prop{contentVolume}, \prop{contentVolumeCapcity}, \prop{contentMass}, and \prop{emptyMass} properties. The \vd{MilkCartonLidl} instances are \vd{OpenableObjects}; thus, they have the \prop{openSurfaces} property. The environment also contains the \vd{FrankaPanda} robot and the system has access to an \vd{Oracle} instance, which can be queried for encyclopaedic knowledge.

We also defined \vd{Pour}, \vd{Grasp}, \vd{Release}, \vd{Transport}, \vd{MoveOwnGripper}, \vd{ScrewBottle}, \vd{UnscrewBottle}, \vd{MeasureObjectWeight}, \vd{MeasureEmptyWeight}, and \vd{MeasureOpenSurfaces} \vd{Skills}, each with a defined Behavior Tree implementation to execute on the robot.

\commenting{
The \vd{DrinkingMugInstance} has known \prop{contentLevel} $= 0$.

Figure \ref{fig:initial_state} visualizes the concepts and the properties we defined to model a household environment. \todo{summary, description of the concept relations and the relevant properties for the task of filling the bowl with milk.}.

\todo{describe property hooks, actions and skills needed for this task.
ChangeConfidence-Action, implemented as MeasureWeightSkill
    - add property hook on \vd{Assign\template{Number}}:mass that, if the container is empty, then the mass is the emptyMass
}

\todo{We want to show the benefit of computation hints for determining the unknown \prop{contentVolume} property of the two \vd{MilkCarton}-Instances from Figure \ref{fig:initial_state}.}
}

\commenting{
\begin{align*}
    &\text{let } o = \text{Instance\template{MilkCarton}};\\
    &\text{let } m = \text{Instance\template{Milk}};\\
    &m.density: \text{Number} = 1025 \left[\frac{kg}{m^3}\right]\\
    &o.content: \text{Sequence\template{Instance\template{Object}}} = [m]\\
    &m.isContentOf: \text{Optional\template{Instance\template{Container}}} = o\\
    &o.contentVolume: \text{Number} = UNKNOWN\\
    &m.mass: \text{Number} = UNKNOWN\\
    &m.volume: \text{Number} = UNKNOWN\\
    &o.mass = \sum_i{o.content[i].mass}\\
    &if \text{ len(}o.content\text{)} == 1:\\
    &\quad m.mass = m.containedIn.(mass - emptyMass);\\
    &\quad m.volume = m.mass \times m.density;\\
    &\quad o.contentVolume = o.content[0].volume = m.volume;
\end{align*}
}

We defined the following computation hints for the \vd{PhysicalEntity} and \vd{Container} concepts.
\begin{flalign*}
&\forall e: \text{Instance\template{PhysicalEntity}}\ :&&\\
&\quad\quad e.density = \frac{e.mass}{e.volume};\ e.volume = \frac{e.mass}{e.density}&&\\ 
&\quad\quad e.mass = e.volume \cdot e.density&&\\
&\quad\quad \text{if } e.containedIn\text{ != empty :}&&\\
&\quad\quad\quad e.mass = e.containedIn.contentMass -&&\\
&\quad\quad\quad\quad\quad\quad\quad -\sum_{\mathrlap{x\in e.containedIn.content \setminus \{e\}}}{x.mass};&&
\end{flalign*}
\begin{flalign*}
&\forall c: \text{Instance\template{Container}}\ :&&\\
&\quad\quad c.contentMass = c.mass - c.emptyMass;&&\\
&\quad\quad c.contentVolume = \sum_{\mathrlap{x \in c.content}}{x.volume};&&
\end{flalign*}

In the following sections, we will write $m_1$ and $m_2$ for the \vd{MilkCartonLidl} instances, $milk_i$ for the contained \vd{Milk} in instance $i$, and $mug$ for the \vd{DrinkingMug} instance.

\subsection{All Property Values Known}\label{ssec:exp_normal}
For the first experiment, we specify all the needed instance property values: $m_1\text{.\prop{contentVolume}}=0.4L$, $m_2\text{.\prop{contentVolume}}=0.3L$, $mug\text{.\prop{contentVolume}}=0L$, $milk_{m_1}\text{.\prop{density}} = milk_{m_2}\text{.\prop{density}} = 1025\frac{kg}{m^3}$, $m_1\text{.\prop{content}} = \{milk_{m_1}\}$, $m_2\text{.\prop{content}} = \{milk_{m_2}\}$, $m_1\text{.\prop{openSurfaces}} = \{\}$ ($m_1$ is closed), and $m_2\text{.\prop{openSurfaces}} = \{\}$. Specifying $milk_{m_1}\text{.\prop{containedIn}} = m_1$ is not needed because we defined property hooks on \prop{content} and \prop{containedIn} to keep the properties consistent. Other instance properties are unknown or set to their default value, as shown in Figure~\ref{fig:initial_state}.

The solution is for the \vd{FrankaRobot} from Figure \ref{fig:initial_state} to \vd{MoveOwnGripper} to $m_1$, open $m_1$ by \vd{UnscrewBottle}, \vd{Pour} its content into $mug$, \vd{Release} $m_1$, \vd{MoveOwnGripper} to $m_2$, open it by \vd{UnscrewBottle}, and \vd{Pour} $0.1L$ of $milk_{m_2}$ into $mug$.

\begin{table}[htbp]
\centering
\caption{Planning times (mean ± std. dev.) over 1000 runs.}
\label{tab:exp_reduction_results}
\begin{tabularx}{\linewidth}{l *{3}{>{\centering\arraybackslash}X}}
\toprule
\textbf{Experiment} & \textbf{Full CH} & \textbf{Reduced CH} & \textbf{Reduction} \\
\midrule
Time [ms] & 43.12 ± 0.0015 & 38.52 ± 0.0041 & 10.7\% \\
\bottomrule
\end{tabularx}
\end{table}
We ran the planner on a full CH that also includes assembly data of objects and on the same CH reduced with the method in \ref{ssec:reduce_ch} using $d = 3$. Table \ref{tab:exp_reduction_results} shows the reduction in planning time thanks to planning with less data. The main speed-up is thanks to the reduction in the amount of data needed to clone after each step of the planning procedure.


\subsection{Unknown \prop{ContentVolume}}
In a more realistic scenario, in which the system does not know the amount of content in non-transparent containers, $m_1$.\prop{contentVolume} is unknown. In this case, the planner \vd{Pours} all $milk_{m_2}$ into $mug$, leaving $m_2$ empty. Because $m_1$.\prop{contentVolume} is unknown, the planner must execute a \skill to measure it or use a computation hint to infer the value from other related ones. In the CH, we did not define any \skill to measure \prop{contentVolume}, so the planner mixes using computation hints and \vd{Skills} to determine the unknown $m_1$.\prop{contentVolume}, as shown in the top-left of Figure~\ref{fig:computation_hints}.
\commenting{
\begin{figure}
    \centering
    \includegraphics[width=\linewidth]{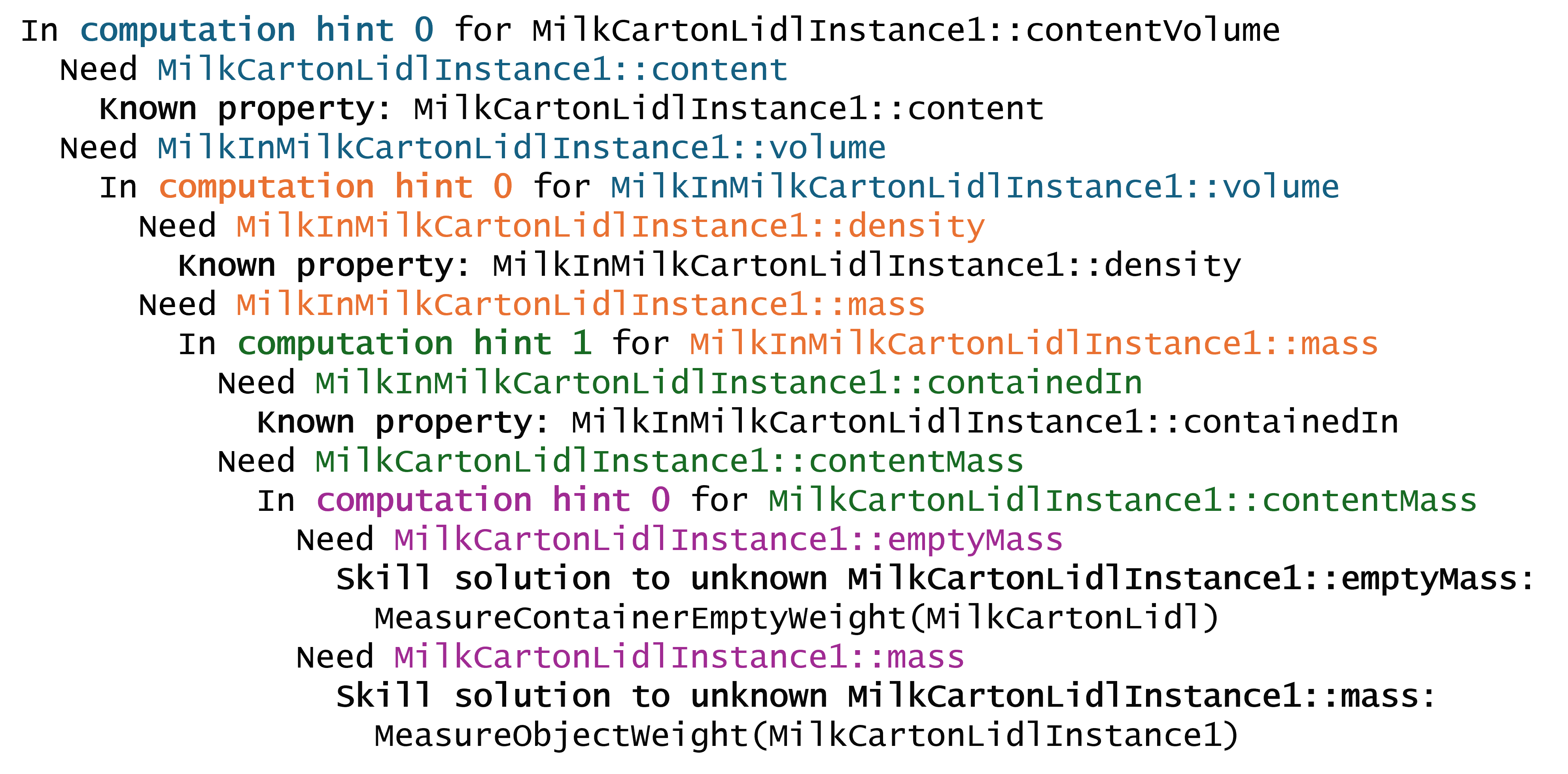}
    \caption{The computation hints from \ref{ssec:experiment_setup} determine \prop{contentVolume}.}
    \label{fig:computation_hints_density_known}
\end{figure}
}

Noteworthy is what happens because of the static property of the \vd{Container} concept, \prop{emptyMass}. The static property is inherited by all subconcepts of \vd{Container}, and the value of the property is shared across all instances of a subconcept. So the \prop{emptyMass} of the \vd{MilkCartonLidl} concept will be shared across all instances of \vd{MilkCartonLidl}, but will have a different value than the \prop{emptyMass} property of \vd{DrinkingMug}, whose value is also shared with all \vd{DrinkingMug} instances. This is why the \vd{Skill} \vd{MeasureContainerEmptyWeight} is parametrized not by an instance in Figure \ref{fig:computation_hints}, but by a concept: \vd{MilkCartonLidl}. In the \skill execution, $m_2$ is the only other known \vd{MilkCartonLidl} instance that is also empty; so it is used to measure the \prop{emptyMass} static property.
\begin{align}
&f_i = \left\lVert\mathcal{F}_{ext, i}[:\!3]\right\rVert = \left\lVert\left(\left(J^T(\theta)\right)^{-1}\tau_{ext, i}(\theta)\right)[:\!3]\right\rVert\label{eq:ext_torque_to_force}\\
&\overline{m} = \sum_i \frac{f_i}{g}, \ Var_m = \frac{1}{n-1}\sum_i \left(\frac{f_i}{g} - \overline{m}\right)^2, \ \sigma_m = \sqrt{Var_m}\label{eq:average_and_variation}
\end{align}
Figure \ref{fig:measure_weight_execution} shows the \vd{FrankaRobot} executing the BT defined for the \vd{MeasureObjectWeight} \vd{Skill}. We collect 100 samples of external torque measurements and use Equations \ref{eq:ext_torque_to_force} and~\ref{eq:average_and_variation} to determine the measurement variation. This, along with the average of the sample and the measurement timestamp, is used to update $m_1$.\prop{mass} in the CH. A similar measurement performed on $m_2$ updates the \prop{emptyMass} of \vd{MilkCartonLidl}. The measurements $m_1\text{.\prop{mass}} = 7.01$, $\sigma_{m_1\text{.\prop{mass}}} = 9.15\cdot 10^{-3}$, $m_2\text{.\prop{emptyMass}} = 6.46$, $\sigma_{m_2\text{.\prop{emptyMass}}} = 9.87\cdot 10^{-3}$ lead to $m_1\text{.\prop{contentVolume}}=0.5L$ with $c(m_1\text{.\prop{contentVolume}}, t) = 0.98$. The required confidence of $m_1$.\prop{contentVolume} in the \vd{Pour} \skill is $0.9$, and thus planning succeeds.
\begin{figure}
    \centering
    \includegraphics[width=\linewidth]{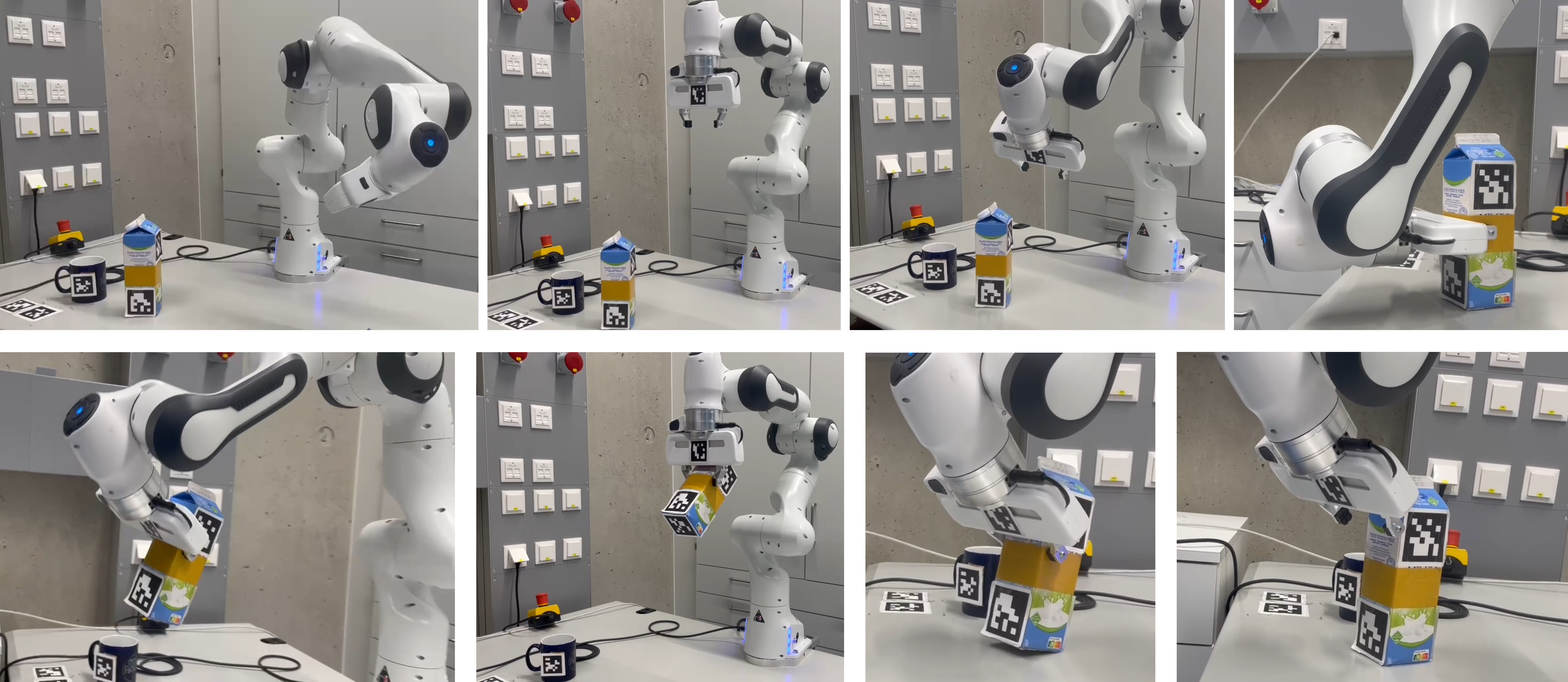}
    \caption{The 8 snapshots show the initial robot pose, the measurement at a precomputed pose of the reference external torque acting on the empty end-effector, approaching the \vd{MilkCartonLidlInstance1}, grasping it, going to the precomputed pose, computing the weight of the object by measuring the external torque acting on the end-effector and subtracting the reference external torque from it, approaching the release pose, and finally releasing the object.}
    \label{fig:measure_weight_execution}
\end{figure}
\commenting{
\begin{figure*}
    \centering
    \includegraphics[width=\linewidth]{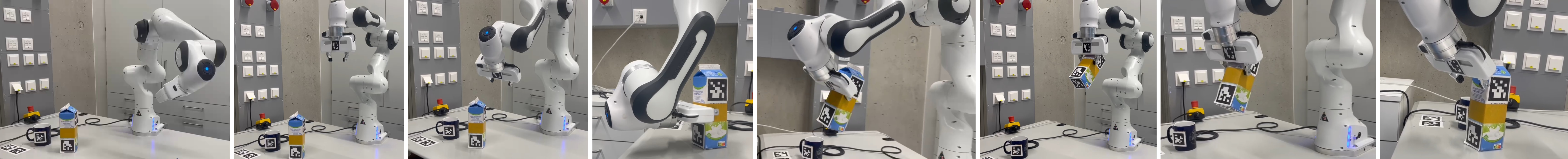}
    \caption{The 8 snapshots show the initial robot pose, the measurement at a precomputed pose of the reference external torque acting on the empty end-effector, approaching the \vd{MilkCartonLidlInstance1}, grasping it, going to the precomputed pose, computing the weight of the object by measuring the external torque acting on the end-effector and subtracting the reference external torque from it, approaching the release pose, and finally releasing the object.}
    \label{fig:measure_weight_execution}
\end{figure*}
}

\subsection{Unknown \prop{ContentVolume} And \prop{Density}}
In addition to $m_1$.\prop{contentVolume} being unknown, we also set $milk_{m_1}$.\prop{density} to be unknown for this experiment. Using the \vd{Skill} described in \ref{ssec:execution}, the planner accesses an encyclopaedic \vd{Oracle} and asks about the \vd{Milk}'s density, as in the top-right of Figure \ref{fig:computation_hints}. Its returned value, $1025\left[\frac{kg}{m^3}\right]$, is then used in the computation hint for \prop{contentVolume}.
\commenting{
\begin{figure}
    \centering
    \includegraphics[width=\linewidth]{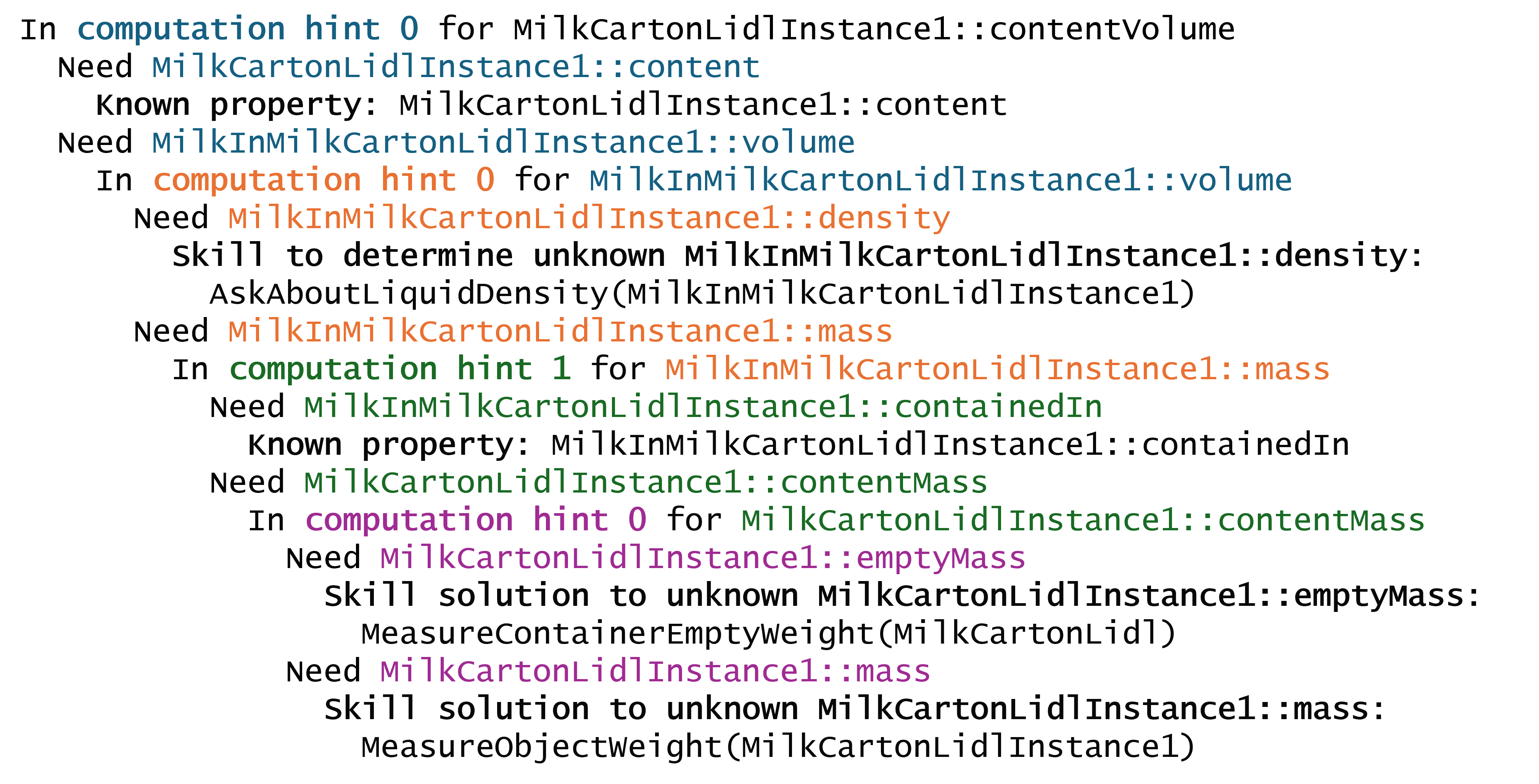}
    \caption{This solution shows the planner querying an LLM to retrieve the unknown \prop{density} value of milk.}
    \label{fig:computation_hints_density_unknown}
\end{figure}
}

\subsection{Unknown \prop{OpenSurfaces} of \vd{MilkCartonLidlInstance1}}
A requirement of the \vd{Pour} \vd{Skill} is that both the \prop{from} and \prop{into} instances are opened, if they are \vd{OpenableObjects}. This check relies on the \vd{OpenableObject}'s \prop{openSurfaces} property, which we also set as unknown for $m_1$ in this experiment.

\begin{figure}.
    \centering
    \includegraphics[width=\linewidth]{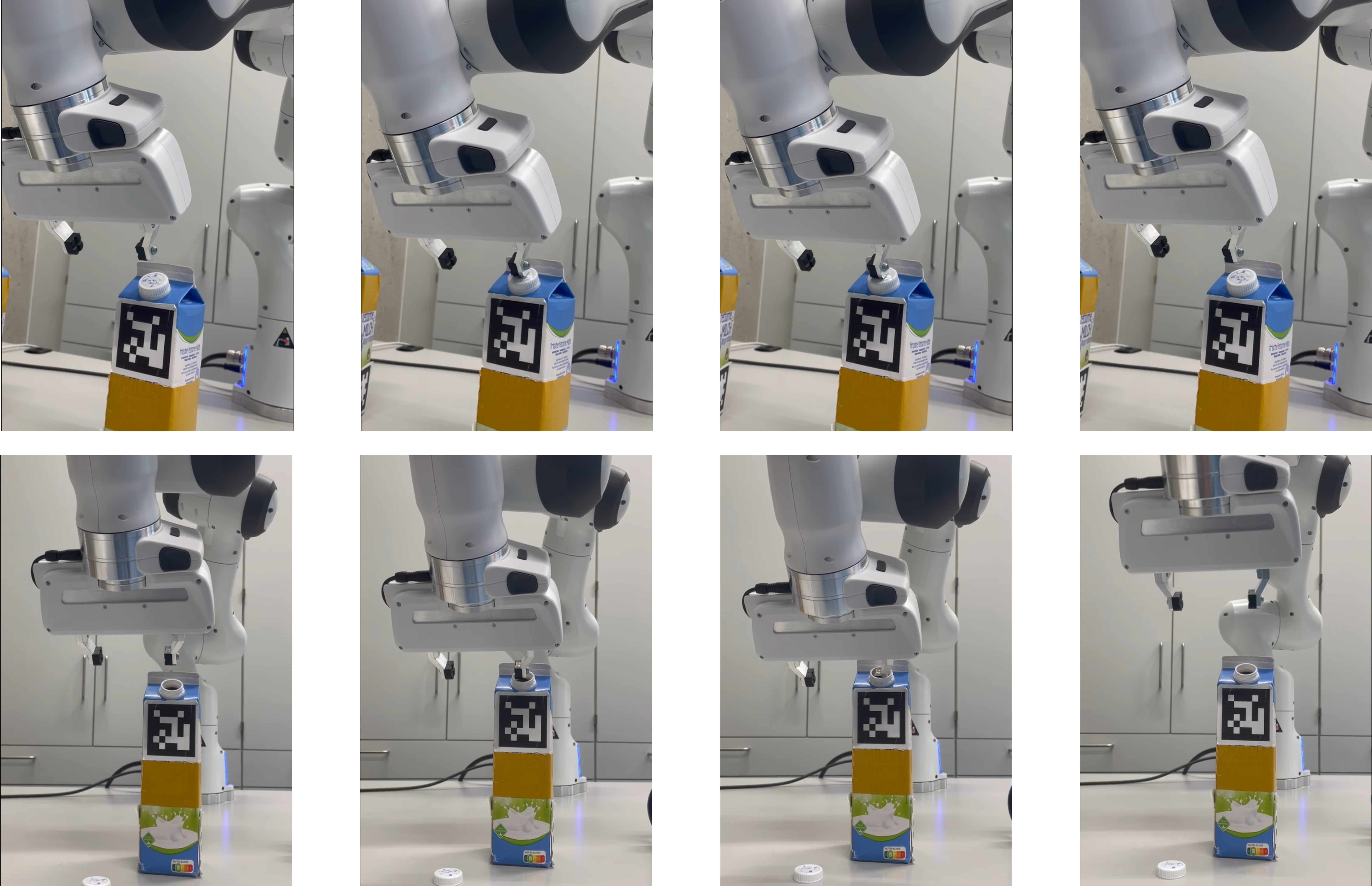}
    \caption{The two rows show the robot measuring the \prop{openSurfaces} of a closed and open \vd{MilkCartonLidl} instance, respectively.}
    \label{fig:exp_measure_open_surfaces}
\end{figure}

The \vd{MeasureOpenSurfaces} \vd{Skill}'s execution is shown in Figure \ref{fig:exp_measure_open_surfaces}. The \skill is used when, e.g., the camera doesn't see the opening of the \vd{MilkCarton} instance and the system does not have the knowledge about an instance's \prop{openSurfaces}. 

\subsection{No Empty Instance Available in Environment}
Because the computation hint for a \vd{Liquid}'s \prop{mass} relies on knowing the \prop{emptyMass} property of its \vd{Container}, by removing \vd{MilkCartonInstance2} from the environment, the planner is unable to determine a solution. This happens because there is no implemented \vd{Skill} to measure a \vd{Liquid}'s \prop{volume} and no other defined computation hint in the CH for the planner to infer the \vd{Milk}'s \prop{volume} from other measurements.

\section{CONCLUSION}
This paper presents a framework to coordinate sensing, planning, and acting in household environments. Given a task specified in Concept Hierarchy (CH) format, our planner tries to find a solution within its current knowledge. If no solution can be found due to unknown or low-confidence property values, the planner tasks the robot that acts as a sensor to measure the unknown values. The planner can also apply the backward inference process, the proposed computation hints, to infer unknown or uncertain properties from related property values or measurements thereof. 

Our proposed confidence computation from the measurement variance and time passed since the last measurement is used by the planner to leverage between 1) measuring unknown or uncertain properties using different \skills that have different sensor precisions, 2) inferring property values from other related ones, and 3) measuring related properties themselves to increase the confidence in the inference. 


The proposed experiments show the success of our method in handling real-world uncertain situations, such as not knowing how much content there is inside an opaque container, and not knowing whether the container is open. The execution implementation of the (measuring) \skills on the robot was represented by Behavior Trees, stored in the CH. We also show the reduction in planning time due to our proposed task-specific reduction-to-essential-knowledge method.

We acknowledge that the proposed confidence computation and propagation scheme is quite naive. Especially, not modeling that different sensors and different measurements are more accurate in certain ranges of values than others. We wanted to show a proof-of-concept framework that \textit{can} take into account confidence values in its planning. Future work includes extending the confidence computation with methods from probabilistic programming \cite{introductionProbabilisticProgramming}, such as Bayesian Networks, Markov chains, or variational inference methods.

\bibliographystyle{IEEEtran}
\bibliography{references}

\end{document}